\documentclass[letterpaper,10pt,conference]{ieeeconf}
\IEEEoverridecommandlockouts
\PassOptionsToPackage{nocompress}{cite}
\usepackage{amsmath,amssymb,graphicx,booktabs,array,cite,url,float,stfloats}
\usepackage[table]{xcolor}
\newcolumntype{E}{>{\columncolor[gray]{0.945}}r}
\newcommand{\evalruleabove}{%
  \makebox[0pt][r]{\rule[\dimexpr\arraystretch\ht\strutbox+\belowrulesep\relax]%
    {\linewidth}{\lightrulewidth}}}
\usepackage[hidelinks]{hyperref}
\newcommand{\refdoi}[1]{doi: \href{https://doi.org/#1}{\nolinkurl{#1}}}
\newcommand{\seeToPush}{\textbf{See2Push}}
\title{\LARGE\bf \seeToPush{}: Distilling Privileged Policies into Point-Cloud Policies for Non-Prehensile Loco-Manipulation}
\author{Minghao Zou, Xun Tu, and Karthik Desingh\\
{\normalfont\normalsize University of Minnesota, Twin Cities}}
\newcommand{\hold}[1]{\ensuremath{#1\,\mathrm{cm}/#1^{\circ}}}

\newcommand{\fillerText}{%
  \begingroup
  \count254=0
  \loop\ifnum\count254<52\relax
    blahblah\space
    \advance\count254 by 1
  \repeat
  \unskip\endgroup}
\newcommand{\fillSection}[1]{%
  \begingroup
  \count255=0
  \loop\ifnum\count255<#1\relax
    \fillerText\par
    \advance\count255 by 1
  \repeat
  \endgroup}
\begin{document}
\bstctlcite{see2pushIEEEstyle}
\maketitle
\thispagestyle{empty}
\pagestyle{empty}

\begin{abstract}
Goal-directed object rearrangement through non-prehensile loco-manipulation requires learning effective contact interactions across objects with diverse geometries. While existing state-based policies have demonstrated promising performance in this task, they require reliable object state estimation during deployment. To address these challenges, we present \seeToPush{}, a framework for learning point cloud-based non-prehensile loco-manipulation policies for a quadrupedal mobile manipulator using onboard sensing. We first train a privileged teacher policy through reinforcement learning using a \textit{contact-reset} strategy that combines proximal and broad resets through performance-based sampling to improve sample efficiency. We then distill the teacher policy into an egocentric, point cloud-based student policy operating on depth observations from onboard cameras. The student receives supervision from both the teacher's predicted actions and latent object representation. We evaluate \seeToPush{} in simulation using a Boston Dynamics Spot equipped with an arm across ten objects with distinct geometries, spanning rigid, wheeled, and articulated swivel categories. Our simulation results demonstrate that the proposed \textit{contact-reset} strategy improves sample efficiency during teacher training across all three object categories compared with other exploration baselines. Furthermore, incorporating supervision from the teacher's latent object representation improves the student's success rate by 13.5\% over action-only distillation, averaged across object categories under position and yaw tolerances of \(5\,\mathrm{cm}\) and \(5^\circ\), respectively. Project Webpage: {\urlstyle{same}\url{https://rpm-lab-umn.github.io/see2push/}}
\end{abstract}

\begin{figure}[!t]
\centering
\includegraphics[width=\columnwidth]{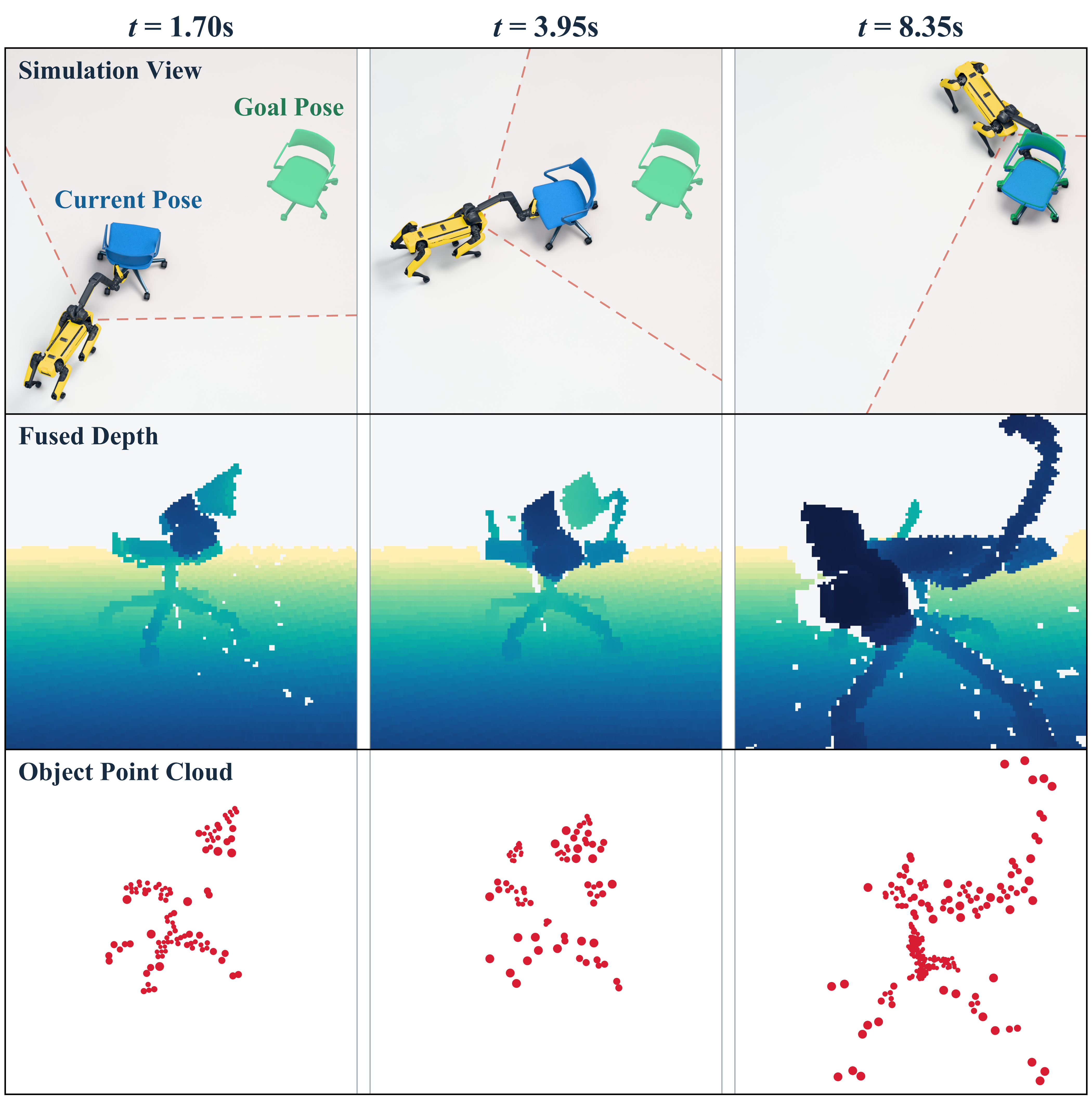}
\caption{\textbf{\seeToPush{}: Point-cloud-based non-prehensile loco-manipulation for object pose alignment.} Spot maneuvers a swivel chair toward a target pose (green). Columns show three interactions from one rollout. Red dashed lines mark the outer limits of the front cameras' combined horizontal field of view. The middle row shows fused depth from the front-left and front-right cameras. The bottom row shows partial object point clouds (red) from both front cameras and the gripper camera.}
\label{fig:qivi-teaser}
\end{figure}

\section{Introduction}

Loco-manipulation is an essential capability for legged robots assisting humans in everyday environments, where they may need to rearrange objects of varying sizes, shapes, and physical properties. Non-prehensile manipulation~\cite{jeon2024wholebody} enables robots to rearrange large objects through contact interactions such as pushing and sliding without requiring a stable grasp. To achieve goal-directed object rearrangement, the robot must control both the position and orientation of the object through these interactions. Diverse kinematic structures of the objects further complicate this process, particularly for articulated objects. Effective non-prehensile loco-manipulation therefore requires adapting contact interactions to the geometry and kinematic structure of the object.

Model-based approaches such as model predictive control (MPC)~\cite{hogan2020reactive} have demonstrated closed-loop trajectory tracking in non-prehensile manipulation by explicitly modeling contact dynamics and optimizing control inputs to achieve desired object motions. However, accurately modeling complex contact dynamics across objects with diverse geometries and physical properties remains challenging. Reinforcement learning (RL) offers an alternative by enabling robots to learn manipulation behaviors from interactions in massively parallel simulation~\cite{jeon2024wholebody}. Recent studies on non-prehensile loco-manipulation have demonstrated goal-directed rearrangement of objects with primitive geometries~\cite{dadiotis2025pushing} and chairs~\cite{tolomei2026contact,temesgen2026learn2push} by adopting reward-based exploration strategies that encourage the robot to reach potential contact locations on the object. Despite this progress, several existing methods rely on accurate object pose estimation through external tracking systems during real-world deployment~\cite{dadiotis2025pushing,tolomei2026contact}, limiting their applicability in environments without such hardware. Meanwhile, visual loco-manipulation using onboard cameras has been demonstrated in mobile grasping~\cite{liu2025vbc} and long-horizon pick-and-place~\cite{he2026viral}. However, goal-directed object rearrangement through non-prehensile loco-manipulation involves sustained object--ground contact. The robot must perceive the object from partial observations and continuously adapt its contact interactions without relying on a stable grasp.

In this work, we present \seeToPush{}, a framework for learning point cloud-based non-prehensile loco-manipulation policies for goal-directed object rearrangement using onboard sensing. Our approach consists of two stages. First, we train a privileged teacher policy through RL in simulation with access to ground-truth object states. Inspired by OmniReset~\cite{yin2026omnireset}, we introduce a \textit{contact-reset} strategy to facilitate exploration by providing dense coverage of potential contact regions across the object geometry through diverse initial robot--object configurations. As teacher performance improves, we progressively shift from proximal resets to broad resets, enabling the teacher to learn last-meter navigation~\cite{lee2026lastmeter} and reach manipulation-ready poses. We then distill the privileged teacher policy into an egocentric, point cloud-based student policy that operates using onboard sensors. Beyond action supervision, we leverage the teacher's latent object representation to guide how the student perceives the object from partial point cloud observations.

The main contributions of this work are as follows:
\begin{itemize}
  \item A \textit{contact-reset} strategy for non-prehensile loco-manipulation that combines dense coverage of potential contact configurations across the object geometry with performance-based sampling of proximal and broad resets.
  \item A point cloud-based policy distillation framework that jointly distills actions and latent object representations for non-prehensile loco-manipulation under partial observability.
  \item A comprehensive evaluation of the framework in simulation across ten objects with diverse geometries and kinematic structures, including rigid, wheeled, and articulated swivel chairs.
\end{itemize}

\section{Related Work}

\subsection{Quadrupedal Loco-Manipulation}

Recent advances in learning-based whole-body control have enabled quadrupedal robots to perform diverse loco-manipulation tasks~\cite{fu2023wholebody,zhu2025relic,pan2024roboduet}. Prehensile approaches manipulate objects by establishing and maintaining stable grasps, enabling tasks such as object transportation and rearrangement~\cite{liu2025vbc,tu2026grasptags,wang2024quadwbg,zhang2025multistage}. Non-prehensile approaches instead exploit contact interactions such as pushing to rearrange large or difficult-to-grasp objects without requiring a stable grasp~\cite{jeon2024wholebody,dadiotis2025pushing,tolomei2026contact,temesgen2026learn2push}. Although existing non-prehensile approaches have demonstrated effective object transportation and pose alignment, several rely on explicit object state information during inference~\cite{dadiotis2025pushing,tolomei2026contact,temesgen2026learn2push}. In this work, we investigate goal-directed object rearrangement through non-prehensile loco-manipulation across diverse object categories, including articulated objects, using onboard sensing. Variations in object geometry and contact dynamics complicate the discovery of effective robot--object interactions, while partial object observations pose additional challenges for object perception and control.

\subsection{Reset-Based Exploration in Reinforcement Learning}

Exploration remains a fundamental bottleneck in reinforcement learning, as informative reward signals are often difficult to obtain through random exploration in high-dimensional state spaces. In non-prehensile manipulation, prior work has employed task-specific reward shaping to guide exploration and facilitate the discovery of effective contact interactions~\cite{dadiotis2025pushing,tolomei2026contact,temesgen2026learn2push}. A complementary line of work exploits control over initial state distributions in simulation to accelerate policy learning by initializing agents in states that are otherwise difficult to encounter through exploration~\cite{florensa2017reverse,bauza2024demostart}. Recent advances have further highlighted the importance of constructing diverse reset distributions~\cite{yin2026omnireset} and adapting reset sampling to policy performance~\cite{zhang2026balanced} to improve state-space coverage and sample efficiency. Inspired by these advances, we investigate how a \textit{contact-reset} strategy facilitates exploration for goal-directed object rearrangement.

\subsection{Visual Policy Distillation}

Teacher--student distillation facilitates policy learning under partial observability by exploiting privileged information available in simulation to train teacher policies that supervise students operating on visual observations~\cite{chen2020cheating}. This paradigm has been applied to diverse robotic tasks, including object grasping, multi-stage pick-and-place, and long-horizon loco-manipulation~\cite{liu2025vbc,zhang2025multistage,he2026viral}. Beyond action supervision, intermediate latent supervision has been explored alongside action imitation for humanoid fall mitigation and recovery~\cite{azulay2026vigor}. Observation histories have further been incorporated into control policies to exploit temporal information and mitigate partial observability~\cite{he2026viral,bhardwaj2026viserdex,azulay2026vigor}. Building upon these approaches, we investigate latent and action distillation from privileged teacher policies to point cloud-based student policies for non-prehensile loco-manipulation.

\section{Methodology}

\begin{figure}[!t]
  \centering
  \includegraphics[width=\columnwidth]{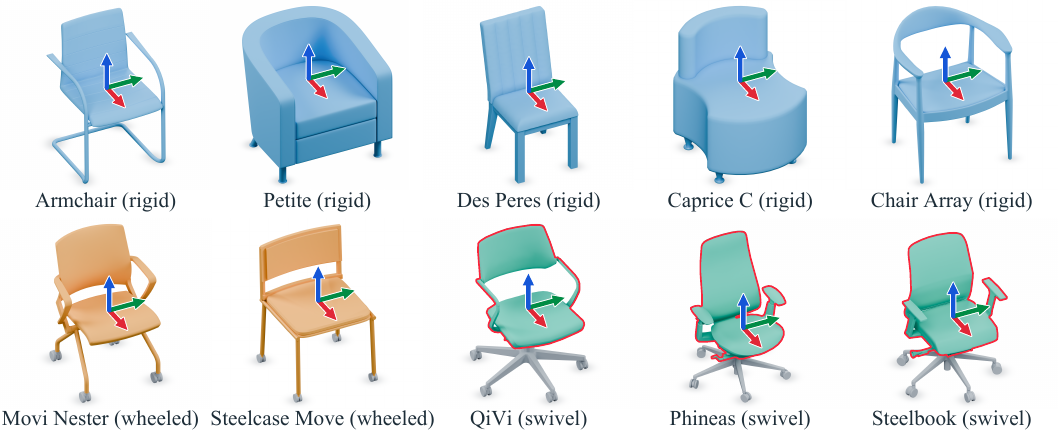}
  \caption{\textbf{Objects and their task frames.} Ten chairs across three categories are considered. For swivel chairs, red outlines highlight the upper assemblies, which rotate independently of the lower bases and define the task frames for pose evaluation.}
  \label{fig:chair-task-frames}
\end{figure}

\begin{figure*}[!t]
  \centering
  \includegraphics[width=\textwidth]{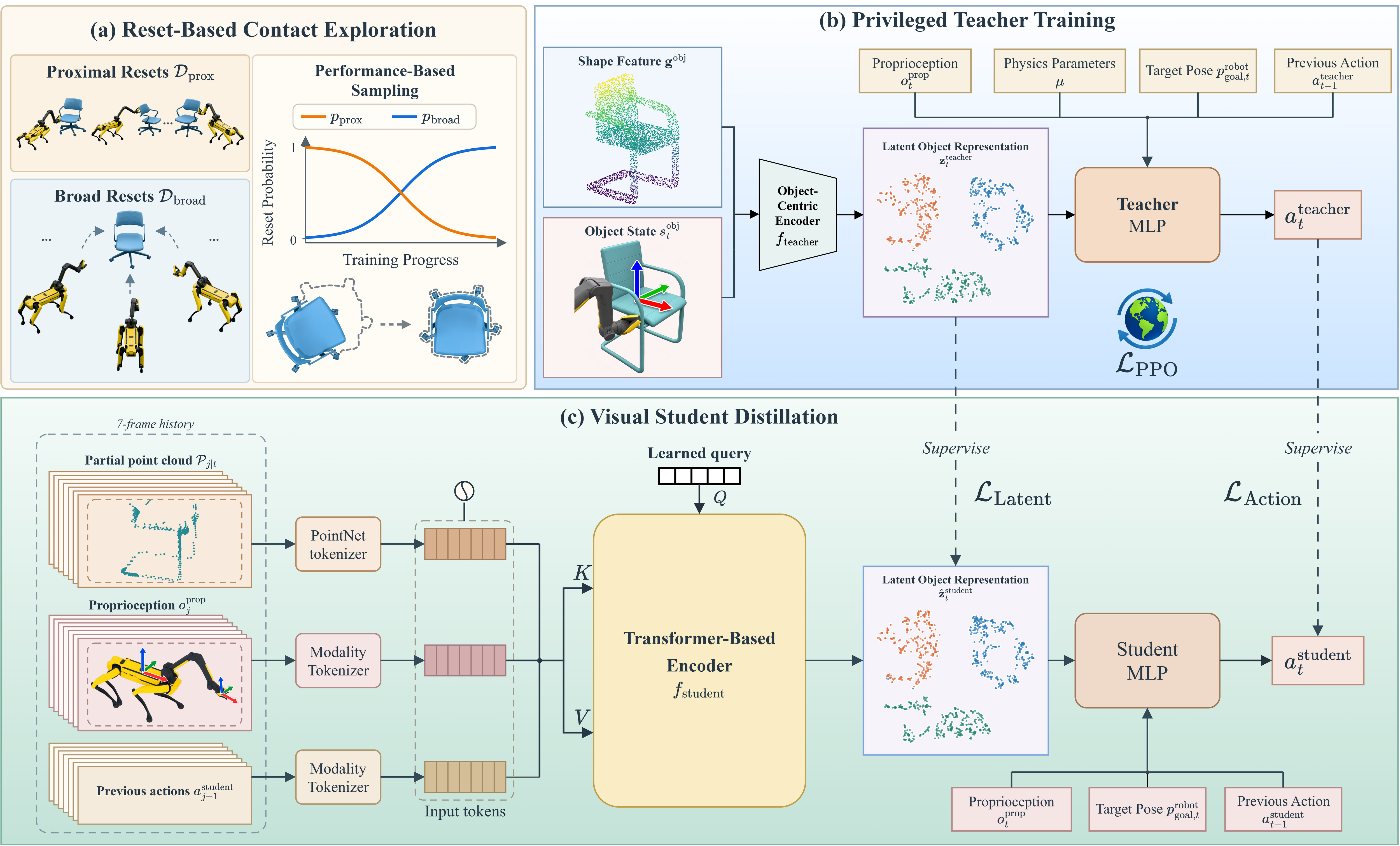}
  \caption{\textbf{\seeToPush{} training pipeline.} (a) To facilitate exploration, we progressively shift from proximal resets to broad resets as teacher performance improves. (b) The privileged teacher policy is trained through reinforcement learning in simulation using ground-truth object states, geometry, and physics parameters. (c) The teacher's predicted actions and latent object representations jointly supervise a point cloud-based student policy operating on a seven-frame history of partial object point clouds, proprioception, and previous actions. The latent object representations are visualized using t-SNE across the three swivel chairs.}
  \label{fig:framework-pipeline}
\end{figure*}

We consider goal-directed object rearrangement through non-prehensile loco-manipulation, in which a legged mobile manipulator moves an object to a target pose \(p_{\mathrm{goal}}^{\mathrm{world}}\in SE(2)\). Each object is associated with a task frame \(\mathcal F_{\mathrm{task}}\) with planar pose \(p_{\mathrm{task}}^{\mathrm{world}}\in SE(2)\). For rigid chairs, the task frame coincides with the object frame, whereas for wheeled and articulated swivel chairs, it is attached to the chassis and upper assembly, respectively, as illustrated in Fig.~\ref{fig:chair-task-frames}. The objective is to align \(p_{\mathrm{task}}^{\mathrm{world}}\) with \(p_{\mathrm{goal}}^{\mathrm{world}}\).

The control problem is formulated as a goal-conditioned partially observable Markov decision process (POMDP)~\cite{smallwood1973pomdp}. At each timestep \(t\), the underlying state \(s_t\in\mathcal S\) includes the robot state \(s_t^{\mathrm{robot}}\) and object state \(s_t^{\mathrm{obj}}\). The robot receives a partial observation \(o_t=(\mathcal P_t,o_t^{\mathrm{prop}})\in\mathcal O\), consisting of a partial object point cloud \(\mathcal P_t\) and noisy robot \mbox{proprioception \(o_t^{\mathrm{prop}}\)}.

We first train a teacher policy \(\pi_{\mathrm{teacher}}\) with access to robot proprioception \(o_t^{\mathrm{prop}}\) and privileged object information, including the ground-truth object state \(s_t^{\mathrm{obj}}\), object shape feature \(g^{\mathrm{obj}}\), and physics parameters \(\mu\), to maximize the expected discounted return:
\begin{equation}
J(\pi_{\mathrm{teacher}}) =
\mathbb E_{\tau\sim\pi_{\mathrm{teacher}}}
\left[\sum_{t=0}^{T-1}\gamma^t r(s_t,a_t^{\mathrm{teacher}},p_{\mathrm{goal}}^{\mathrm{world}})\right].
\end{equation}

The teacher is then distilled into a point cloud-based student policy \(a_t^{\mathrm{student}}=\pi_{\mathrm{student}}(\mathcal H_t,p_{\mathrm{goal},t}^{\mathrm{robot}})\), where \(\mathcal H_t\) denotes a history of partial observations \(o_j\) and the student's previous actions \(a_{j-1}^{\mathrm{student}}\).

\subsection{Reset-Based Contact Exploration}
\label{sec:contact-reset-exploration}

Our \textit{contact-reset} strategy combines two reset distributions~\cite{yin2026omnireset,zhang2026balanced} to facilitate exploration during teacher training. For proximal resets (\(\mathcal D_{\mathrm{prox}}\)), initial robot--object configurations are precomputed to provide dense coverage of potential contact interactions across the object geometry. For broad resets (\(\mathcal D_{\mathrm{broad}}\)), initial robot configurations are randomly sampled relative to the object, subject to physical feasibility and object visibility constraints.

\textbf{1) Proximal Reset Construction:} We densely sample surface points and their corresponding outward normals from the object collision geometry to construct a set of contact anchors \(\mathcal C=\{(\mathbf p_i,\mathbf n_i)\}_{i=1}^{N_{\mathrm{anchor}}}\). We exclude low-lying anchors to avoid end-effector collisions with the ground, as well as those whose surface normals have a large component along the gravity axis. For each anchor, the target end-effector position is given by \(\mathbf p^\star=\mathbf p+\epsilon\mathbf n\), where a small offset \(\epsilon\) prevents initial penetration into the object. Starting from randomly sampled arm configurations and perturbed base poses, we use bounded inverse kinematics to jointly adjust the base pose and arm configuration, positioning the end effector at \(\mathbf p^\star\) and orienting it toward the surface along \(-\mathbf n\). We then check for collisions and perform ray casting from the onboard depth cameras to verify physical feasibility and object visibility. The accepted configurations are precomputed offline and cached on the GPU for efficient reset sampling~\cite{yin2026omnireset}.

\textbf{2) Performance-Based Sampling:} We adapt the probability of sampling proximal resets based on teacher performance:
\[
\mathcal D_k=p_k\mathcal D_{\mathrm{prox}}+(1-p_k)\mathcal D_{\mathrm{broad}},
\]
where \(p_k\) denotes the probability of sampling proximal resets at policy update \(k\). For each object, teacher performance is measured by the average pose-alignment reward \(\bar r_k^{\mathrm{align}}\) over the final steps of completed episodes. To obtain a smoothed estimate of teacher performance, we maintain an exponential moving average (EMA):
\[
m_k=(1-\alpha)m_{k-1}+\alpha\bar r_k^{\mathrm{align}}.
\]
The probability of sampling proximal resets \(p_k\) decreases linearly from 1 to 0 as \(m_k\) increases from \(m_{\min}\) to \(m_{\max}\). This strategy facilitates the discovery of effective contact interactions during early training and progressively encourages the teacher to approach the object and establish contacts from diverse initial robot configurations.

In practice, we retain contact anchors satisfying \(p_z>0.12\,\mathrm{m}\) and \(\lvert n_z\rvert<0.55\), with \(\epsilon_{\max}=0.05\,\mathrm{m}\). We sample \(N_{\mathrm{anchor}}=1{,}000\) candidate anchors and retain 4,000 proximal reset configurations per object. The average pose-alignment reward \(\bar r_k^{\mathrm{align}}\) is computed over the final 40 environment steps of completed episodes, with \(\alpha=0.05\), \(m_{\min}=0.20\), and \(m_{\max}=0.80\).

\subsection{Privileged Teacher Training}
\label{sec:privileged-teacher-training}

\textbf{1) Teacher Policy:} As illustrated in \hyperref[fig:framework-pipeline]{Fig.~\ref*{fig:framework-pipeline}(b)}, we train the privileged teacher policy using PPO~\cite{schulman2017ppo} within a hierarchical control framework. The teacher generates a 12-dimensional action \(a_t^{\mathrm{teacher}}\in\mathbb{R}^{12}\), consisting of a 6-dimensional base command~\cite{dadiotis2025pushing} and six arm joint delta commands~\cite{he2026viral}. We adopt ReLIC~\cite{zhu2025relic} as the low-level locomotion policy to track the base commands, while the arm joint position commands are directly tracked by PD controllers. Following VBC~\cite{liu2025vbc}, we use a frozen, pretrained point cloud encoder~\cite{pang2022pointmae} to extract an object shape feature \(g^{\mathrm{obj}}\in\mathbb R^{384}\) from the full object point cloud. An object-centric encoder \(f_{\mathrm{teacher}}\) combines the shape feature with the privileged object state \(s_t^{\mathrm{obj}}\) to produce a latent object representation \(z_t^{\mathrm{teacher}}=f_{\mathrm{teacher}}(g^{\mathrm{obj}},s_t^{\mathrm{obj}})\in\mathbb R^{256}\). The teacher actor takes the latent object representation \(z_t^{\mathrm{teacher}}\), robot proprioception \(o_t^{\mathrm{prop}}\), privileged physics parameters \(\mu\), previous action \(a_{t-1}^{\mathrm{teacher}}\), and target pose \(p_{\mathrm{goal},t}^{\mathrm{robot}}\) as inputs. These inputs are concatenated and processed by an MLP with hidden layer dimensions of \([512,256,128]\) to parameterize the action distribution. For rigid objects, the privileged object state includes their poses, their linear and angular velocities, and their linear and angular accelerations. For wheeled chairs, these quantities are obtained from the chassis, whereas for swivel chairs, they are obtained from both the upper assembly and lower base. Orientations are represented using the continuous 6D rotation representation~\cite{zhou2019rotation}.

\textbf{2) Reward Design:} We adopt a keypoint-based tracking reward~\cite{dadiotis2025pushing,jeon2024wholebody}, where \(d_{\mathrm{kp}}\) measures the discrepancy between the current and target object keypoints, capturing both translational and rotational errors. We additionally define a sparse reward for precise task completion based on the position and yaw errors \(e_{xy}\) and \(e_\psi\). To maintain object visibility and reduce the realizability gap~\cite{chen2020cheating} between the privileged teacher and visual student, we encourage the robot to face the object based on the heading error \(\Delta\psi_{\mathrm{obj}}\). We further encourage sustained end-effector contact to discourage impulsive interactions that may result in excessive contact forces, where \(c_t\) denotes the number of consecutive contact steps and \(c_{\min}\) and \(c_{\max}\) define the contact duration thresholds. To prevent undesirable behaviors, we penalize excessive object tilt and base--object contacts, where \(\theta_{\mathrm{tilt}}\) and \(\theta_{\mathrm{lim}}\) denote the object tilt angle and its threshold, respectively, and \(F_{\mathrm{base\text{-}object}}\) denotes the contact force magnitude. Finally, we introduce regularization terms to encourage smooth and stable manipulation behaviors. Detailed reward definitions and their corresponding weights are provided in \hyperref[tab:teacher-rewards]{Table~\ref*{tab:teacher-rewards}}.

\begin{table}[t]
\centering
\caption{Teacher Reward Terms and Weights}
\label{tab:teacher-rewards}
\footnotesize
\renewcommand{\arraystretch}{1.2}
\setlength{\tabcolsep}{2pt}
\begin{tabular}{@{}>{\raggedright\arraybackslash}p{0.28\columnwidth}>{\centering\arraybackslash}p{0.50\columnwidth}c@{}}
\toprule
Reward term & Definition & Weight \\
\midrule
\multicolumn{3}{@{}l}{\textbf{Task Rewards}} \\
Pose alignment~\cite{jeon2024wholebody} & \(\exp(-d_{\mathrm{kp}}/\sigma_3^2)\) & \(4.0\) \\
Approaching~\cite{dadiotis2025pushing} & \(\exp(\hat v_{xy}\cdot\hat d_{\mathrm{goal},xy}/\sigma_2^2-1)\) & \(0.156\) \\
Precise completion & \(\mathbf 1\{e_{xy}\leq0.05\,\mathrm{m},\ e_\psi\leq5^\circ\}\) & \(20.0\) \\
Object uprightness & \(\big[1+\exp\!\big(200(\theta_{\mathrm{tilt}}-\theta_{\mathrm{lim}})\big)\big]^{-1}\) & \(0.30\) \\
Base heading & \(\exp(-\lvert\Delta\psi_{\mathrm{obj}}\rvert/\sigma_\psi)\) & \(0.50\) \\
Continuous contact & \scalebox{0.75}{\(\operatorname{clip}((c_t-c_{\min}+1)/(c_{\max}-c_{\min}+1),0,1)\)} & \(0.05\) \\
\addlinespace
\multicolumn{3}{@{}l}{\textbf{Regularization}} \\
Base--object contact & \(\mathbf 1\{F_{\mathrm{base\text{-}object}}>2\,\mathrm{N}\}\) & \(-4.0\) \\
Action rate & \(\lVert a_t-a_{t-1}\rVert_2^2\) & \(-0.05\) \\
Action smoothness & \(\lVert a_t-2a_{t-1}+a_{t-2}\rVert_2^2\) & \(-0.05\) \\
Joint acceleration & \(\lVert\ddot q_t\rVert_2^2\) & \(-5\times10^{-7}\) \\
Joint torque & \(\lVert\tau_t\rVert_2^2\) & \(-5\times10^{-4}\) \\
Base roll--pitch rates & \(\omega_{\mathrm{roll}}^2+\omega_{\mathrm{pitch}}^2\) & \(-0.25\) \\
\bottomrule
\end{tabular}
\end{table}

\textbf{3) Performance-Based Curriculum Learning:} Inspired by prior work on curriculum learning~\cite{bhardwaj2026viserdex,narvekar2020curriculum}, we progressively adjust regularization weights, proprioceptive noise, and action delays based on the smoothed teacher performance estimate \(m_k\) defined in \hyperref[sec:contact-reset-exploration]{Section~\ref*{sec:contact-reset-exploration}}. As teacher performance improves, we progressively increase a shared multiplier \(\lambda_k\) applied to the last five regularization terms in \hyperref[tab:teacher-rewards]{Table~\ref*{tab:teacher-rewards}}. To improve robustness to noisy sensor readings and control latency, we increase the proprioceptive noise scale \(\eta_k\) and the probability of a one-step action delay \(p_k^{\mathrm{delay}}\).

\subsection{Point Cloud-Based Student Policy}

\textbf{1) Student Observation:} We construct partial object point clouds from three onboard depth cameras mounted on the front-left, front-right, and gripper of the Boston Dynamics Spot robot. Object pixels are identified using ground-truth segmentation masks provided by the simulator and back-projected into 3D using the corresponding camera intrinsics. The resulting point clouds are transformed into the current robot base frame \(\mathcal F_t^{\mathrm{robot}}\) and fused to obtain a partial object point cloud \(\mathcal P_t=\{\mathbf p_{t,i}\}_{i=1}^{N}\), where \(\mathbf p_{t,i}\in\mathbb R^3\). The fused point cloud is then downsampled to 512 points. We maintain a temporal history of point clouds, proprioception, and previous high-level actions to mitigate partial observability. The observation history is denoted as \mbox{\(\mathcal H_t=\{(\mathcal P_{j\mid t},o_j^{\mathrm{prop}},a_{j-1}^{\mathrm{student}})\}_{j=t-H+1}^{t}\)}, where \(H=7\) denotes the history length and \(\mathcal P_{j\mid t}\) denotes the point cloud captured at timestep \(j\) and transformed into the current robot base frame \(\mathcal F_t^{\mathrm{robot}}\).

\textbf{2) Student Architecture:} The student consists of a Transformer-based encoder \(f_{\mathrm{student}}\) and a goal-conditioned MLP. We employ modality-specific tokenizers to process the observation history \(\mathcal H_t\), using a simplified PointNet~\cite{ze2024dp3} for partial point clouds and separate linear projections for proprioception and previous actions. The resulting tokens are augmented with learned modality embeddings~\cite{kim2021vilt} and sinusoidal temporal encodings~\cite{vaswani2017attention}, followed by self-attention for multimodal temporal fusion. A learned query~\cite{jaegle2022perceiverio} attends to the encoded tokens through cross-attention, with its output projected to the estimated latent object representation \(\hat{\mathbf z}_t^{\mathrm{student}}=f_{\mathrm{student}}(\mathcal H_t)\in\mathbb R^{256}\). The student actor takes the estimated latent object representation \(\hat z_t^{\mathrm{student}}\), current proprioception \(o_t^{\mathrm{prop}}\), previous high-level action \(a_{t-1}^{\mathrm{student}}\), and target pose \(p_{\mathrm{goal},t}^{\mathrm{robot}}\) as inputs to predict the student action \(a_t^{\mathrm{student}}\in\mathbb R^{12}\).

\textbf{3) Latent and Action Distillation:} We distill the privileged teacher policy into a point cloud-based student policy using DAgger~\cite{ross2011dagger}, where the teacher provides supervision at states visited by the student to mitigate distribution shift. Throughout student distillation, initial robot configurations are sampled exclusively from the broad reset distribution \(\mathcal D_{\mathrm{broad}}\). Beyond action supervision, we leverage the teacher's latent object representation to guide how the student perceives the object from partial point cloud observations. The distillation loss is defined as
\[
\begin{aligned}
\mathcal L_{\mathrm{distill}} &= \lambda_{\mathrm{latent}}\left\|\hat z_t^{\mathrm{student}}-z_t^{\mathrm{teacher}}\right\|_2^2 \\
&\quad + \lambda_{\mathrm{action}}\left\|a_t^{\mathrm{student}}-a_t^{\mathrm{teacher}}\right\|_2^2.
\end{aligned}
\]

\subsection{Domain Randomization}

To reduce the possible sim-to-real dynamics gap, we randomize object physical parameters, including mass and static and dynamic friction coefficients. For articulated objects, we additionally randomize initial swivel joint configurations, per-link masses and friction coefficients, and joint compliance. Proprioceptive noise and action delays are progressively introduced during teacher training through the performance-based curriculum described in \hyperref[sec:privileged-teacher-training]{Section~\ref*{sec:privileged-teacher-training}}.

During student distillation, following prior work on visual sim-to-real transfer~\cite{liu2025vbc,he2026viral,he2024agile}, we apply Gaussian noise, random pixel dropout, and patch dropout to depth images before back-projection. We additionally perturb camera extrinsics in both position and orientation to account for differences in camera mounting configurations. During student distillation, we maintain the maximum randomization levels established during teacher training.

\setlength{\textfloatsep}{12pt plus 2pt minus 2pt}
\section{Results}
\subsection{Experimental Setup}

\textbf{Training Setup:} All experiments are conducted in Isaac Lab~\cite{mittal2025isaaclab} using a Boston Dynamics Spot equipped with an arm. We evaluate our framework across ten chairs with diverse geometries and kinematic structures, including five rigid chairs, two wheeled chairs, and three articulated swivel chairs (Fig.~\ref{fig:chair-task-frames}). The high-level policies operate at 20~Hz. For each object category, privileged teacher policies are trained with 20,480 parallel simulation environments. The point cloud-based student policies are subsequently distilled with 1,536 parallel environments.

\textbf{Evaluation Metrics:} Each evaluation episode has a maximum duration of 30~seconds. To assess the precision and stability of non-prehensile loco-manipulation, we employ the following metrics:

\begin{itemize}[\labelindent=0pt\labelsep=0.36em\itemsep=0pt\topsep=0pt]
  \item \textbf{Success Rate} (\(\mathrm{SR}_{15}\uparrow\), \(\mathrm{SR}_{10}\uparrow\), and \(\mathrm{SR}_{5}\uparrow\))\textbf{:} Percentage of episodes in which both planar position and yaw errors remain within the specified tolerances (\hold{15}, \hold{10}, and \hold{5}, respectively) throughout the final second of the episode.
  \item \textbf{Position Error} (\(E_{xy}\downarrow\))\textbf{:} Mean terminal planar position error between the task frame and the target pose.
  \item \textbf{Yaw Error} (\(E_\psi\downarrow\))\textbf{:} Mean terminal absolute yaw error between the task frame and the target pose.
  \item \textbf{Fall Rate} (\(\mathrm{FR}\downarrow\))\textbf{:} Percentage of episodes in which either the robot or the object falls.
\end{itemize}

\begin{figure*}[h]
  \centering
  \includegraphics[width=\textwidth]{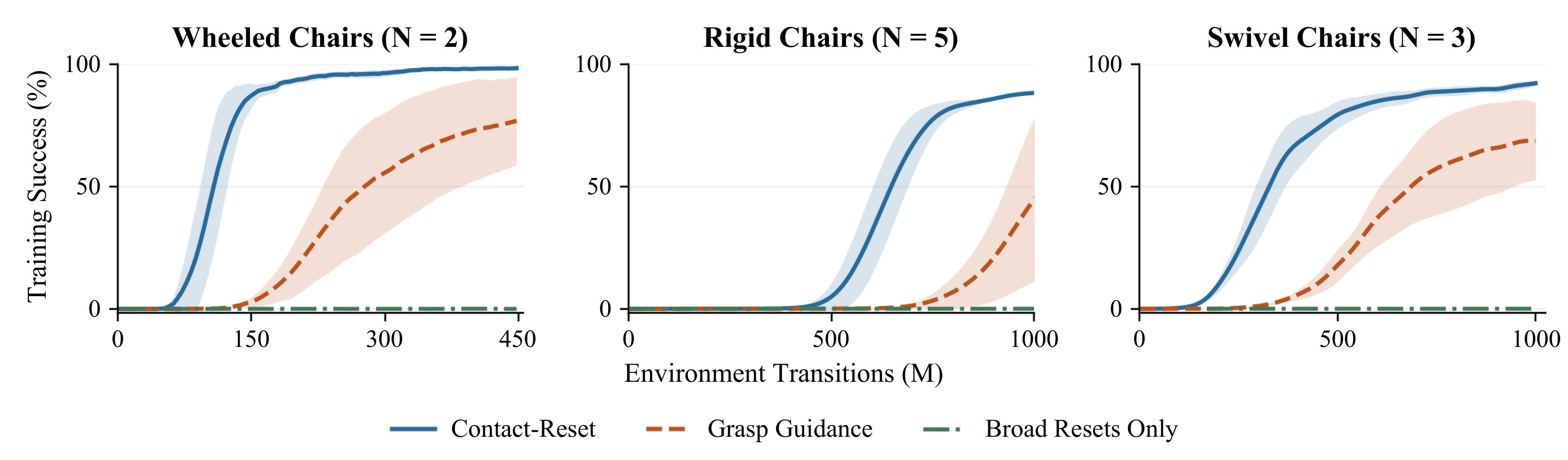}
  \caption{\textbf{Training success across three exploration strategies.} Training success is measured using position and yaw tolerances of 15~cm and \(15^\circ\), respectively. Curves and shaded regions represent the mean and one standard deviation across three independent training seeds for Contact-Reset and Grasp Guidance. Broad Resets Only uses a single training seed. Contact-Reset achieves faster learning and higher training success than both exploration baselines across all three object categories.}
  \label{fig:teacher-training-success}
\end{figure*}

\subsection{Experiments on Teacher Exploration}

To investigate the effectiveness of the proposed \textit{contact-reset} strategy in facilitating exploration during teacher training, we implement and compare three exploration strategies:
\begin{itemize}[\labelindent=0pt\labelsep=0.36em\itemsep=0pt\topsep=0pt]
  \item \textbf{Contact-Reset (Ours):} Initial robot configurations are sampled from the proximal and broad reset distributions according to the performance-based sampling schedule described in Section~\ref{sec:contact-reset-exploration}.
  \item \textbf{Grasp Guidance:} Following~\cite{tolomei2026contact}, an auxiliary reaching reward guides exploration toward sampled grasp targets, while a multi-critic RL framework is employed to reduce value estimation variance arising from \mbox{conflicting objectives}.
  \item \textbf{Broad Resets Only:} Initial robot configurations are sampled exclusively from the broad reset distribution, without proximal resets or auxiliary reaching rewards.
\end{itemize}

\noindent\textbf{Training Curves:} We compare the logged training success across the three exploration strategies using position and yaw tolerances of 15~cm and \(15^\circ\), respectively. Within each object category, the strategies are compared under matched training budgets of 450M environment transitions for wheeled chairs and 1.0B for rigid and swivel chairs. As shown in Fig.~\ref{fig:teacher-training-success}, Contact-Reset achieves faster learning and higher mean training success than Grasp Guidance across all three object categories, while Broad Resets Only achieves negligible training success within the considered training budgets. These results suggest that the proposed \textit{contact-reset} strategy facilitates the discovery of effective manipulation behaviors and improves sample efficiency during teacher training.

\begin{table}[t]
\centering
\caption{Teacher Policy Evaluation Across Object Categories}
\label{tab:teacher-evaluation}
\footnotesize
\renewcommand{\arraystretch}{1.15}
\setlength{\tabcolsep}{1.5pt}
\begin{tabular*}{\columnwidth}{@{\extracolsep{\fill}}llrrrEEr@{}}
\toprule
Category & Method &
\shortstack{\(\mathrm{SR}_{15}\)\\(\%) \(\uparrow\)} &
\shortstack{\(\mathrm{SR}_{10}\)\\(\%) \(\uparrow\)} &
\shortstack{\(\mathrm{SR}_{5}\)\\(\%) \(\uparrow\)} &
\shortstack{\(E_{xy}\)\\(cm) \(\downarrow\)} &
\shortstack{\(E_{\psi}\)\\(\({}^\circ\)) \(\downarrow\)} &
\shortstack{\(\mathrm{FR}\)\\(\%) \(\downarrow\)} \\[\aboverulesep]
Wheeled & Grasp Guidance & 76.82 & 59.77 & 22.72 & 13.50 & 11.43 & 3.97\evalruleabove \\
        & Contact-Reset & \textbf{96.03} & \textbf{95.18} & \textbf{84.70} & \textbf{8.29} & \textbf{4.82} & \textbf{2.28} \\[3pt]
Rigid   & Grasp Guidance & 48.70 & 39.92 & 14.24 & 55.48 & 37.41 & 8.78 \\
        & Contact-Reset & \textbf{92.24} & \textbf{90.89} & \textbf{73.83} & \textbf{8.88} & \textbf{6.14} & \textbf{5.42} \\[3pt]
Swivel  & Grasp Guidance & 76.87 & 67.06 & \textbf{30.99} & 19.41 & 9.16 & \textbf{0.09} \\
        & Contact-Reset & \textbf{90.54} & \textbf{73.44} & 23.48 & \textbf{10.55} & \textbf{6.13} & 0.30 \\
\bottomrule
\end{tabular*}
\end{table}

\noindent\textbf{Manipulation Performance:} We further evaluate the teacher policies trained with Contact-Reset and Grasp Guidance under identical task distributions. Results are averaged over three independent training seeds, with 256 evaluation episodes per chair per policy across four evaluation seeds.

As shown in Table~\ref{tab:teacher-evaluation}, Contact-Reset achieves higher \(\mathrm{SR}_{15}\) and \(\mathrm{SR}_{10}\), as well as lower terminal position and yaw errors, across all three object categories. For wheeled and rigid chairs, Contact-Reset substantially improves \(\mathrm{SR}_{5}\) by 62.0 and 59.6 percentage points, respectively. These results demonstrate the effectiveness of the proposed \textit{contact-reset} strategy in learning non-prehensile loco-manipulation policies for goal-directed object rearrangement.

\subsection{Experiments on Student Distillation}

We evaluate the \seeToPush{} student policy against the following baselines and report the performance of the privileged teacher used for distillation as a reference.

\begin{itemize}[\labelindent=0pt\labelsep=0.36em\itemsep=2pt\topsep=2pt]
  \item \textbf{VBC Student:} Following VBC~\cite{liu2025vbc}, the student uses a CNN to process multi-view depth images and object masks and is trained through action distillation.
  \item \textbf{w/o Latent Distillation:} The student is trained solely through action distillation, without supervision from the teacher's latent object representation.
  \item \textbf{w/o History:} The student receives only the current observation, without incorporating temporal observation history.
  \item \textbf{w/o Transformer:} The Transformer is replaced with an MLP for multimodal fusion.
\end{itemize}

\noindent\textbf{Manipulation Performance:} For each object category, all student policies are distilled from the same privileged teacher under matched training budgets (approximately 30M environment transitions per policy). Each policy is evaluated over 512 episodes per chair across four common evaluation seeds under identical sampled task conditions. Results are averaged across chairs within each category. Bold italic and bold indicate the best and second-best results among visual student policies, respectively.

As shown in Table~\ref{tab:student-evaluation}, \seeToPush{} achieves higher \(\mathrm{SR}_{15}\), \(\mathrm{SR}_{10}\), and \(\mathrm{SR}_{5}\) than VBC Student across all three object categories, with improvements in \(\mathrm{SR}_5\) of 28.3, 45.5, and 8.2 percentage points for wheeled, rigid, and swivel chairs, respectively. Among all visual policies, \seeToPush{} achieves the highest \(\mathrm{SR}_5\) and the lowest terminal position error across all three categories, while closely approaching the privileged teacher in \(\mathrm{SR}_{15}\) for wheeled and swivel chairs.

\noindent\textbf{Ablation Analysis:} As shown in \hyperref[tab:student-evaluation]{Table~\ref*{tab:student-evaluation}}, \seeToPush{} achieves higher \(\mathrm{SR}_5\) than all three ablation variants across the object categories. Removing latent distillation reduces \(\mathrm{SR}_5\) by 31.4, 6.0, and 3.1 percentage points for wheeled, rigid, and swivel chairs, respectively, highlighting the benefit of supervising the student with the teacher's latent object representation beyond action imitation. The performance degradation observed when removing observation history suggests that temporal observations help mitigate partial observability. Replacing the Transformer with an MLP also reduces \(\mathrm{SR}_5\) across all three object categories, supporting the use of attention-based multimodal fusion for goal-directed object rearrangement.

\begin{table*}[t]
\centering
\caption{Student Policy Evaluation Across Object Categories}
\label{tab:student-evaluation}
\footnotesize
\renewcommand{\arraystretch}{1.15}
\setlength{\tabcolsep}{1pt}
\begin{tabular*}{\textwidth}{@{\extracolsep{\fill}}lrrrEEr@{\hspace{8pt}}rrrEEr@{\hspace{8pt}}rrrEEr@{}}
\toprule
& \multicolumn{6}{c}{\textbf{Wheeled Chairs (\(N=2\))}}
& \multicolumn{6}{c}{\textbf{Rigid Chairs (\(N=5\))}}
& \multicolumn{6}{c}{\textbf{Swivel Chairs (\(N=3\))}} \\
\cmidrule(lr){2-7}\cmidrule(lr){8-13}\cmidrule(l){14-19}
Method & \shortstack{\(\mathrm{SR}_{15}\)\\(\%) \(\uparrow\)} &
\shortstack{\(\mathrm{SR}_{10}\)\\(\%) \(\uparrow\)} &
\shortstack{\(\mathrm{SR}_{5}\)\\(\%) \(\uparrow\)} &
\shortstack{\(E_{xy}\)\\(cm) \(\downarrow\)} &
\shortstack{\(E_{\psi}\)\\(\({}^\circ\)) \(\downarrow\)} &
\shortstack{\(\mathrm{FR}\)\\(\%) \(\downarrow\)} &
\shortstack{\(\mathrm{SR}_{15}\)\\(\%) \(\uparrow\)} &
\shortstack{\(\mathrm{SR}_{10}\)\\(\%) \(\uparrow\)} &
\shortstack{\(\mathrm{SR}_{5}\)\\(\%) \(\uparrow\)} &
\shortstack{\(E_{xy}\)\\(cm) \(\downarrow\)} &
\shortstack{\(E_{\psi}\)\\(\({}^\circ\)) \(\downarrow\)} &
\shortstack{\(\mathrm{FR}\)\\(\%) \(\downarrow\)} &
\shortstack{\(\mathrm{SR}_{15}\)\\(\%) \(\uparrow\)} &
\shortstack{\(\mathrm{SR}_{10}\)\\(\%) \(\uparrow\)} &
\shortstack{\(\mathrm{SR}_{5}\)\\(\%) \(\uparrow\)} &
\shortstack{\(E_{xy}\)\\(cm) \(\downarrow\)} &
\shortstack{\(E_{\psi}\)\\(\({}^\circ\)) \(\downarrow\)} &
\shortstack{\(\mathrm{FR}\)\\(\%) \(\downarrow\)} \\[\aboverulesep]
Teacher (Privileged) & 95.61 & 91.99 & 72.85 & 6.32 & 6.12 & 1.76 & 94.30 & 93.87 & 88.20 & 6.74 & 3.82 & 4.69 & 88.41 & 71.74 & 31.84 & 11.19 & 7.18 & 2.15\evalruleabove \\[\aboverulesep]
\textit{Student Baselines} & & & & & & & & & & & & & & & & & &\evalruleabove \\
VBC Student~\cite{liu2025vbc} & 94.24 & 83.59 & 35.16 & 8.95 & 7.48 & \textbf{\textit{1.37}} & 73.16 & 62.50 & 32.73 & 19.49 & 16.81 & 20.39 & 80.53 & 58.98 & 21.55 & 13.45 & 10.41 & 2.93 \\
w/o Latent Distillation & 91.60 & 79.39 & 32.13 & 9.22 & 7.85 & 1.76 & 84.80 & 83.63 & 72.27 & 14.21 & 9.43 & 13.12 & 85.16 & \textbf{\textit{67.71}} & \textbf{26.69} & \textbf{11.15} & \textbf{8.33} & \textbf{\textit{1.69}} \\
w/o History & 92.38 & 83.40 & 43.85 & 8.90 & 8.35 & \textbf{1.66} & \textbf{85.70} & 84.41 & 73.48 & 13.42 & 9.52 & \textbf{12.27} & 84.64 & 66.41 & 26.24 & 11.49 & 8.56 & \textbf{2.02} \\
w/o Transformer & \textbf{94.43} & \textbf{89.06} & \textbf{62.01} & \textbf{7.17} & \textbf{7.37} & 1.76 & 85.51 & \textbf{84.45} & \textbf{75.86} & \textbf{13.27} & \textbf{8.82} & 12.66 & \textbf{85.74} & 66.54 & 26.43 & 12.93 & 8.84 & 2.21 \\[\aboverulesep]
\textbf{\seeToPush{} (Ours)} & \textbf{\textit{95.21}} & \textbf{\textit{91.31}} & \textbf{\textit{63.48}} & \textbf{\textit{6.48}} & \textbf{\textit{6.60}} & 1.86 & \textbf{\textit{86.91}} & \textbf{\textit{86.25}} & \textbf{\textit{78.24}} & \textbf{\textit{12.13}} & \textbf{\textit{7.68}} & \textbf{\textit{11.45}} & \textbf{\textit{86.13}} & \textbf{67.38} & \textbf{\textit{29.75}} & \textbf{\textit{10.84}} & \textbf{\textit{8.08}} & \textbf{2.02}\evalruleabove \\
\bottomrule
\end{tabular*}
\end{table*}

\section{Discussion and Conclusion}
We present \seeToPush{}, a framework for learning point cloud-based non-prehensile loco-manipulation policies for a quadrupedal mobile manipulator. Our simulation experiments across ten chairs with diverse geometries and kinematic structures demonstrate that the proposed \textit{contact-reset} strategy improves sample efficiency during teacher training and facilitates goal-directed object rearrangement. Furthermore, supervision from the teacher's latent object representation complements action distillation, enabling visual student policies to achieve more precise pose alignment under partial observability. Future work will evaluate the learned student policy on a real-world robotic platform to assess its sim-to-real transfer performance.

\newcommand{\BIBdecl}{\interlinepenalty=10000}
\IEEEtriggeratref{31}
\bibliographystyle{IEEEtran}
\bibliography{references}
\end{document}